\documentclass[11pt,a4paper]{article}
\usepackage[margin=25mm]{geometry}
\usepackage[utf8]{inputenc}
\usepackage[T1]{fontenc}
\usepackage{lmodern}
\usepackage{amsmath,amssymb}
\usepackage{booktabs}
\usepackage{array}
\usepackage{graphicx}
\usepackage{tikz}
\usetikzlibrary{arrows.meta,positioning}
\usepackage{xcolor}
\usepackage{microtype}
\usepackage{enumitem}
\usepackage[numbers,sort&compress]{natbib}
\usepackage[hidelinks]{hyperref}

\setlist{nosep}
\newcommand{\orch}{Orchelio}
\newcommand{\field}[1]{\texttt{#1}}

\title{\orch: Priority-Aware, Prompt-Blind Routing across Local and Commercial LLMs\\[4pt]
  \large Not every request deserves a frontier model}
\author{Fumiaki Kan\\ MindTech LLC\\ \texttt{dev@mindtech.tokyo}}
\date{December 15, 2026}

\begin{document}
\maketitle

\begin{abstract}
Large language models (LLMs) vary widely in capability, cost, and latency, spanning local
open-weight models and commercial APIs whose prices differ by two orders of magnitude. Frontier
models earn their price on hard requests, but not every request is hard. Therefore,
routing each request to a suitable model saves cost and time at little loss of accuracy. But
existing routers optimise one trade-off, go stale as models change, split local from commercial models, or read
the prompt. We present \orch{}, a router that matches each request to a model or combination of
models across local and commercial LLMs under a user-set priority over quality, cost, and speed.
Software on the user's machine classifies each request into a small set of categories and sends only a short feature record to
a cloud service, which holds a centrally measured performance table and returns an execution plan
to run locally with the user's own keys. Prompts and responses never reach the
cloud, so routing adds no party that reads the user's data or holds their keys. We test
30 open-weight and 10 commercial models on four benchmark families. Against always calling the
most expensive commercial model, a balanced priority retains 95--98\% of the accuracy at
2--20\% of the cost on all four families, a saving of 80--98\%; a priority on quality retains
99--102\% of the accuracy at 71--83\% of the cost on three of the four; and
a priority on speed cuts response time to 42--56\% on three families at 98--101\% of the
accuracy. On a 24~GB GPU, the balanced priority over the open-weight pool cut the measured GPU
energy by 68\% and the time by half against the best single model, at 87--97\% of its accuracy.
Such a coarse category loses little routing accuracy, and routing decisions hold across
languages.
Models change fast: two table rebuilds in a month each changed the best
open-weight model in every category. \orch{} absorbs this by updating the table, not by retraining a router.
\end{abstract}

\section{Introduction}
\label{sec:intro}

Large language models (LLMs) are no longer one thing. Open-weight models now range from under one
billion to hundreds of billions of parameters. A user today can run those that fit a single
24~GB GPU, 0.3 to 32 billion parameters in this paper, on a workstation or a small server through
an inference engine such as Ollama, and hold keys for several commercial APIs whose models differ
by a factor of a hundred in price and by several times in latency. Frontier models earn their
price on hard work: long reasoning, long context, agentic tasks. But the requests an application
sends are not all hard.

Two kinds of evidence say so. First,
usage data: in ChatGPT's consumer traffic, three everyday topics (practical guidance, seeking
information, and writing) account for nearly 80\% of conversations~\citep{chatterji2025chatgpt},
and in more than 100 trillion tokens of traffic on OpenRouter, the models priced near \$35 per
million tokens carry about a thousandth of the volume of models priced near \$2 or below
\$0.40~\citep{aubakirova2026stateofai}. Second, our own measurements: ten commercial models fall
within 2.4 points of each other on arithmetic, and a cheaper model outscores the most expensive one
on two of four benchmark families. Sending every request to a frontier model therefore pays for
capability that most requests do not use.

Users also differ in what they need. One application wants the most accurate answer whatever it
costs, another must stay within a budget, a third must answer within a second, and the same user
may want different things for different requests. The practical way to use this landscape is
therefore to match each request to the model, or combination of models, whose strengths fit it,
under the user's own priority over quality, cost, and speed. That matching is the routing problem, and it has no fixed answer: it
depends on the user's request and priority, and on a landscape that changes every few weeks as models
appear, prices move, and APIs go down.

Several systems route requests among LLMs: learned routers such as RouteLLM~\citep{ong2024routellm},
cascades such as FrugalGPT~\citep{chen2023frugalgpt}, and hosted routers that accept a prompt and
choose the model that answers it (Section~\ref{sec:related}). Each of these addresses part of the
problem, and each leaves part of it open. We identify four gaps.

\begin{enumerate}[label=\textbf{P\arabic*},topsep=\medskipamount]
\item \textbf{One objective.} Existing routers optimise one trade-off: quality against a cost
  threshold, or accuracy under a budget. Speed is rarely a first-class axis, and in most routers the user cannot
  state, per request, how much weight to put on quality, on cost, and on speed. Most routers
  choose among single models, and cascades are built as separate systems. Work that unifies the
  two~\citep{dekoninck2025unified} trades quality against a single cost term under a budget fixed
  in advance, and needs a quality estimate for each individual query.
\item \textbf{Staleness.} A router that is a trained model must be retrained when a new candidate
  appears, and it cannot reflect a price change, or an outage or slowdown of a vendor's API. Few users can afford to
  re-measure every candidate model continuously, so the evidence behind a routing decision is typically
  months old.
\item \textbf{Local and commercial models are routed separately.} Hosted routers see only
  commercial APIs. Local models run at a speed that depends on the user's hardware, which a central
  service cannot know, so systems that handle local models tend to handle only local models.
\item \textbf{The router sees the prompt.} A hosted router receives the full prompt and often the
  response. The routing service thereby becomes one more party that reads the user's data, in
  addition to the LLM vendor that answers the request.
\end{enumerate}

\orch{} addresses the four gaps with one separation. The \emph{evidence} for a routing decision
(how accurate, how expensive, and how fast each model is, for each kind of request) is measured
centrally, once per model rather than once per request or per user, and kept in a versioned performance table
that is rebuilt whenever a model is added and corrected as prices and availability change. The
\emph{decision} for a particular request is derived from that table and from a handful of coarse
features of the request: a five-way category, an output format, an input length, the user's
priority, and the identifiers of the models the user can call. The \emph{prompt itself} never
reaches the cloud service: a resident daemon or a library embedded in the application classifies
the prompt, sends only the feature record to the cloud service, and receives an execution plan (a
single model or a composite of several), which is executed on that machine against local inference engines
and vendor APIs with the user's own keys. The cloud service calls no LLM on the user's behalf and sees neither prompt nor
response, so routing adds no party that reads the user's data or holds the user's keys.

We pair each of the four gaps above (P1--P4) with a mechanism and with a measurement. The measurements come from one set of performance tables
built for the product: 30 open-weight and 10 commercial models on four benchmark families (MMLU,
GLUE, GSM8K, HumanEval+) spanning the five categories, under nine representative priority settings out of the 66 possible, with every
per-question outcome stored so that composites and held-out tests can be computed without new LLM
calls (Section~\ref{sec:measurement}). The sharpest question is the one behind P4: how much does a
router lose by seeing a coarse category, five labels at present, instead of the prompt? Our answer is ``little'', and we
show where the remaining headroom is.

We make the following contributions, each stated as a mechanism and the finding that supports it.

\begin{enumerate}[label=\textbf{C\arabic*},topsep=\medskipamount]
\item \textbf{Priority-aware selection (P1).} One utility function scores single models and five
  kinds of composite plans on measured accuracy, cost, and time, normalised so that a priority means
  the same thing in a pool of small local models and in a pool of commercial APIs
  (Section~\ref{sec:design:utility}). \emph{Finding:} in the commercial pool, the balanced priority keeps
  0.95--0.98$\times$ the accuracy of always calling the most expensive model at 0.02--0.20$\times$
  its cost on all four families, and the quality-first and speed-weighted priorities save cost and
  time at about the baseline's accuracy (Section~\ref{sec:eval:priority}); on a 24~GB GPU, the
  balanced priority over the open-weight pool cut measured GPU energy by 68\%
  (Section~\ref{sec:eval:energy}).
\item \textbf{Measured, versioned evidence instead of a trained router (P2).} The performance table is
  rebuilt from stored outcomes and a monitor corrects availability and speed, so adding a model or
  absorbing a price change is a data update, not a retraining (Section~\ref{sec:measurement}).
  \emph{Finding:} both rebuilds of the open-weight table (14 to 20 to 30 models) changed the best
  model in all five categories, and within days of measurement the monitor found per-token times
  1.5--4.8$\times$ the table's value for three commercial APIs (Section~\ref{sec:eval:staleness}).
\item \textbf{One candidate set across local and commercial models (P3).} Local speed is calibrated
  on the user's machine and commercial speed is measured centrally, and both enter the same utility
  (Section~\ref{sec:design:cloud}). \emph{Finding:} in a mixed pool of 40 models on a CPU-only
  machine, the router sends paraphrase classification to a local 30B mixture-of-experts model at
  zero API cost under the balanced priority and keeps the other families commercial; a GPU or a
  different pool would move the split without changing the router (Section~\ref{sec:eval:mixed}).
\item \textbf{Routing without the prompt (P4).} The feature record contains no prompt text, no embedding,
  and no response (Section~\ref{sec:problem:exposure}). \emph{Finding:} replacing the sentence
  encoder changes the routing outcome by 0.2 points on average over twelve benchmark--priority
  settings; category routing reaches 96.0\% on MMLU where the best single commercial model reaches
  95.2\%; and the classifier agrees with its English decision in 85--98\% of cases across seven
  languages (Section~\ref{sec:eval:blind}). A finer taxonomy could not be judged with the present
  samples (Section~\ref{sec:limitations}).
\item \textbf{Composite plans.} Cascades and gates are candidates like any single model: the same
  utility over quality, cost, and speed scores them from stored per-question outcomes, without the
  prompt, and a composite is offered only when the request allows it, for example when it carries
  tests (Section~\ref{sec:design:utility}). \emph{Finding:} sequential and parallel code cascades
  beat the best single
  open-weight model by $4.56 \pm 1.52$ and $2.68 \pm 0.84$ points, and an agreement gate delivers
  the quality-first point on GSM8K at 0.74$\times$ the cost and 0.60$\times$ the time; on the
  commercial pool the same composites are not significant (Section~\ref{sec:eval:composites}).
\end{enumerate}

\section{Problem setting}
\label{sec:problem}

\subsection{Requests, candidates and priorities}

A \emph{request} is a chat completion call: a list of messages whose last user message we call the
prompt $x$, together with a \emph{priority} $p = (q, c, s)$ of non-negative integers with
$q + c + s = 10$, where $q$, $c$ and $s$ weigh quality, cost and speed. The user's application
sets $p$ per request, or the user picks a named preset such as \emph{balanced} (4/3/3;
Appendix~\ref{app:presets}). We write a priority as $q/c/s$, so 10/0/0 is quality only and 8/2/0 is
quality with some weight on cost.

A \emph{candidate} is a model the user's machine can call: an open-weight model installed in the
local inference engine, or a commercial model for which the user holds an API key. The candidate
set $M$ is determined on the user's machine from what is installed, which keys exist, and the
user's allow and deny lists.

An \emph{execution plan} $\pi$ is either a single model or a composite of several candidates with a
rule for combining their answers. We consider five composite kinds, introduced in
Section~\ref{sec:design:plans} and defined in Appendix~\ref{app:protocol}: sequential cascade, parallel cascade, agreement gate, confidence
gate and majority vote. The plan space $\Pi(M)$ is the set of single models in $M$ plus every
composite whose members are in $M$ and whose preconditions hold (for example, a sequential cascade
on code requires that the request carries tests the user's machine can execute against an answer,
which we call \emph{visible tests}).

\subsection{What the router optimises}

The router does not see the prompt $x$ itself but a short \emph{feature record} $\phi(x)$ computed
from it on the user's machine: a task category, an output format, an input length, and a few flags
(defined in Section~\ref{sec:problem:exposure}). For a request with features $\phi$ and priority
$p$, the router returns
\[
  \pi^\star = \arg\max_{\pi \in \Pi(M)} U(\pi \mid \phi, p),
\]
where $U$ combines an execution plan's expected accuracy on requests like this one, its expected cost, and
its expected time, all taken from measurements rather than predicted per request
(Section~\ref{sec:design:utility}). The router does not try to predict the correctness of a single
answer. Per-request judgement, where it exists, lives inside the composite plans (a visible test
that a cascade stage must pass, two cheap models that must agree, a confidence score above a
threshold) and is executed on the user's machine, after the plan has been chosen.

\subsection{What the router may see}
\label{sec:problem:exposure}

We distinguish three parties: the \emph{user's machine}, which runs the application, the router's
client side and the local models, and holds the API keys; the \emph{cloud service}, operated by
us, which makes the routing decision; and the \emph{LLM vendors}, whose APIs answer the commercial
calls. The design requirement is that the cloud service be \emph{prompt-blind}: for each
request it receives a fixed, short feature record and nothing else. Its other exchanges with the
user's machine (version checks, a periodic count of cached-plan use, and daily aggregate usage
statistics that the user can switch off, Section~\ref{sec:design:continuity}) carry no content of
any request.

\begin{quote}
The feature record $\phi(x)$ sent to the cloud service consists of: the category of the request
(one of five labels), the expected output format (one of four labels), the input length in tokens,
the priority, the name of the pool, the identifiers of the candidate models (optionally with
models the user declares together with their own quality estimate and price), and operational
flags (which local models are loaded in memory, their calibrated speeds, whether visible tests or
token log-probabilities are available, whether the response is streamed, how many alternatives are
wanted, and the client's version and operating system). It contains no text from the prompt, no embedding of it, and no
response.
\end{quote}

The number of categories is a property of the performance table, not of the design: five is the
present choice, and a finer set changes the table and the classifier's head, not the protocol
(Section~\ref{sec:limitations}).

This requirement is deliberately narrow, and we state what it does and does not cover. The record
carries a few bits of information about the content of the request (the category and the format)
and a few integers. Two alternatives would carry more, and we rejected both. (i)~An embedding of
the prompt would not satisfy the requirement, because text can be reconstructed from sentence
embeddings with high fidelity~\citep{morris2023vec2text}; an embedding is, for this purpose, the
prompt. (ii)~An encrypted prompt would satisfy it, but a protocol whose one request body can be
read in full is easier to trust than a cryptographic argument, and the user can verify it by
inspecting the traffic.

The record does not hide everything: the account, the timing and frequency of
requests, the category and length of each, and the list of candidate models remain visible to the
cloud service. \orch{} provides blindness to content, not anonymity against traffic analysis.

The requirement says nothing about the LLM vendors. The full message list of the request is sent
to whichever vendor's model the execution plan selects, exactly as it would be without a router; a composite
plan may send it to two or three. \orch{} adds no party that reads the prompt, and that is the whole of the privacy claim.

\section{System design}
\label{sec:design}

This section describes \orch{} to the depth needed to read the measurements. The protocol and
the definitions of the composite plans are in Appendix~\ref{app:protocol}.

\subsection{Overview}

\begin{figure}[t]
  \centering\small
  \begin{tikzpicture}[
      >={Stealth[length=2mm]},
      box/.style={draw, rounded corners=1pt, align=left, inner sep=5pt, font=\small},
      part/.style={font=\footnotesize},
      lbl/.style={font=\footnotesize, align=center}]
    \node[box, text width=50mm] (daemon) at (0,0) {%
      \textbf{Daemon} (user's machine)\\[2pt]
      \begin{tabular}{@{}l@{}}
        rules evaluation \\ classifier, format detector \\ feature record \\ plan cache \\ executor \\ local log (no prompt text)
      \end{tabular}};
    \node[box, text width=46mm, right=28mm of daemon] (cloud) {%
      \textbf{Cloud service}\\[2pt]
      \begin{tabular}{@{}l@{}}
        performance table (versioned) \\ candidate plans \\ utility \\ monitor
      \end{tabular}\\[3pt]
      \emph{receives no prompt, runs no request}};
    \node[box, above=9mm of daemon.north west, anchor=south west] (app) {Application};
    \node[box, below=9mm of daemon.south west, anchor=north west] (local) {Local engine};
    \node[box, below=9mm of daemon.south east, anchor=north east] (vendor) {Vendor APIs};
    \draw[->, thick] (app.south) -- node[lbl, right] {prompt} (app.south |- daemon.north);
    \draw[->, thick] (daemon.south -| local.north) -- node[lbl, left] {prompt} (local.north);
    \draw[->, thick] (daemon.south -| vendor.north) -- node[lbl, right] {prompt, user's key} (vendor.north);
    \draw[->, dashed] ([yshift=4mm]daemon.east) -- node[lbl, above] {feature record\\(no prompt text)} ([yshift=4mm]cloud.west);
    \draw[<-, dashed] ([yshift=-6mm]daemon.east) -- node[lbl, below] {execution plan} ([yshift=-6mm]cloud.west);
    \draw[->, dotted] (cloud.south) |- node[lbl, pos=0.75, below] {probes} (vendor.east);
  \end{tikzpicture}
  \caption{\orch{} components and data flow. Solid arrows carry the prompt; the dashed arrows
  between daemon and cloud carry only the feature record and the execution plan; the dotted arrow is the
  monitor's probe of the commercial APIs.}
  \label{fig:overview}
\end{figure}
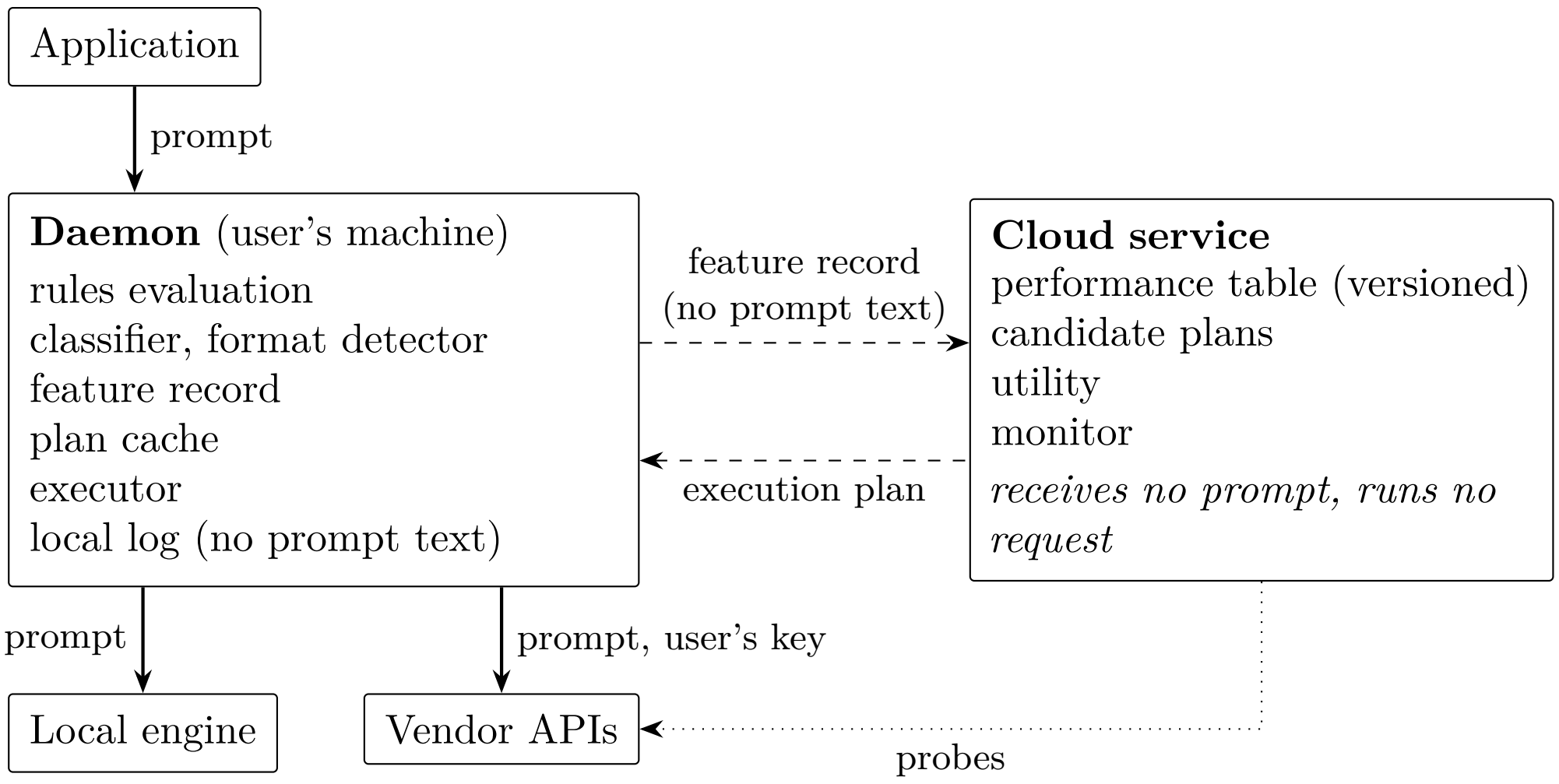

\orch{} has two parts that matter for routing (Figure~\ref{fig:overview}). On the user's machine,
the client side is packaged in the current release as the \emph{daemon} (a library form is
described at the end of this subsection): a resident process that exposes the OpenAI
chat-completion API, so that any client library or tool that speaks that API can use it by changing
the base URL and setting \field{model="orchelio"}. The \emph{cloud service} (the cloud, for short) holds the performance tables
and the selection logic; it calls no LLM on the user's behalf (its monitor probes the commercial
APIs with short requests of its own, Section~\ref{sec:measurement:monitor}). The daemon talks to the local inference
engine (Ollama in the current release) and to the commercial vendors' APIs with the user's own
keys.

For each request the daemon applies the user's rules (explicit constraints such as keeping certain
requests on local models; Section~\ref{sec:design:daemon}), builds the feature record of
Section~\ref{sec:problem:exposure}, and sends it to the cloud in one authenticated HTTP request
unless a cached plan for the same record is still valid. The cloud enumerates the candidate plans,
scores them with the utility below, and returns the best execution plan with alternatives, estimates and
version numbers (Table~\ref{tab:protocol}). The daemon executes the plan, switching to an
alternative on failure.

The daemon is one packaging of the user side, not the essence of the design. The same classifier
and the same cloud contract can be embedded in the application as a library that returns the execution plan
to the application, which calls the models itself. In both forms the prompt never reaches the
cloud service. All measurements in this paper use the daemon, which is the form in the
current release.

\subsection{The daemon}
\label{sec:design:daemon}

\paragraph{Rules.} Not every routing constraint is a matter of measured performance. A user
may be required to keep certain requests on local models, may have a contract that favours one
vendor, or may know from their own tests that one model suits one endpoint; and a user may
want to use a model that the performance table has not measured yet. A table built centrally cannot know any
of this, so the daemon lets the user state it as rules, which take precedence over the cloud's
choice, and the same rules are the second line of continuity when the cloud is unreachable
(Section~\ref{sec:design:continuity}). A rule is a condition on the request's features (or a
regular expression over the prompt, evaluated locally) and an action: a specific model, or
\emph{dynamic}, which delegates to the cloud. Rules may also \emph{declare} a model that is not in
the table, with the user's own quality estimate and price, so that an unmeasured model can still
compete.

\paragraph{Classifier and format.} When routing is dynamic, a small multilingual sentence encoder
with a linear head assigns the latest user message to one of five categories, \field{CODE},
\field{MATH}, \field{SCIENCE}, \field{NLP} and \field{GENERAL}, and a rule-based detector infers
the expected output format: multiple choice (\field{mc}), fixed-label classification (\field{cls}),
free generation (\field{gen}) or code (\field{code}). The format matters because a model's accuracy
differs between choosing a letter and writing a proof, and because it decides which composite
plans are admissible. The choice of encoder is a measured decision
(Section~\ref{sec:measurement:classifier}).

\paragraph{Executor.} The daemon carries out the execution plan it receives from the cloud. It calls the plan's members on
the local inference engine and on the vendors' APIs with the user's own keys, and it performs the
per-request judgement that a composite plan requires (running the visible tests, comparing
extracted answers, computing a confidence score) on the user's machine, so that neither the prompt
nor any answer goes to the cloud. If a call fails, it switches to an alternative carried in the
plan. It records the request's features and outcome, never the prompt text, for the user's local
statistics.

\subsection{The cloud: performance table, candidates and utility}
\label{sec:design:cloud}

A \emph{pool} is a named set of models measured under the same conditions (for example, open-weight
models at 4-bit quantisation, or commercial APIs), with its own performance table. For each pool
the cloud stores, per (category, format) \emph{cell} and per model, the measured accuracy
and the number of samples; per model, prices per token and speed parameters; and the definitions
and measured accuracies of composite plans. The table is versioned; the version travels with every
execution plan.

\paragraph{Candidate plans.}
\label{sec:design:plans}
For a feature record the cloud forms the plan space: every candidate as a single, and every
composite from the table whose members are all in the candidate set and whose preconditions hold.
The five composite kinds (sequential cascade, parallel cascade, agreement gate, confidence gate and
majority vote) are defined in Appendix~\ref{app:protocol}: a cascade returns the answer of a member
that passes the visible tests, and a gate escalates to a stronger model when two cheap models
disagree or one model's confidence is low.
Both cascades are admissible only on code requests that carry visible tests; gates and votes only
on free-generation answers that can be extracted and compared. A composite's expected accuracy is derived from the stored per-question outcomes of its members on
the same questions, so adding a composite costs no new LLM calls; it is measured on questions
separate from those used to choose the members, so that a composite is not credited for having
been selected on its own luck. Its expected cost and time follow from the members' and from the
measured probability that each stage is reached.

\paragraph{Utility.}
\label{sec:design:utility}
Let $w = (w_q, w_c, w_s)$ be the priority normalised to sum to one. For an execution plan $\pi$ with expected
accuracy $\mathrm{acc}(\pi)$ in the request's cell, expected cost $\mathrm{cost}(\pi)$ and expected
time $t(\pi)$, define
\[
  U(\pi) = \frac{\mathrm{acc}(\pi)}{\mathrm{acc}_{\max}}
  \Bigl(1 - \min\bigl(1,\; w_c\, \hat c(\pi) + w_s\, \hat t(\pi)\bigr)\Bigr),
\]
where $\mathrm{acc}_{\max}$ is the highest accuracy among the candidates and $\hat c$, $\hat t$ are
cost and time divided by the largest cost and time among the \emph{single} candidates (so a
composite may exceed 1). Local models, which incur no API charge, enter the cost term at a nominal
price proportional to their active parameter count, so that local and commercial models share one
cost scale (Section~\ref{sec:eval:mixed}). Ties are broken by accuracy, then single over composite, then fewer
members, then lower cost. Two properties of this form matter. Normalising accuracy by the best
candidate and cost and time by the largest cost and time among the single candidates makes the same priority mean the same
thing in a pool of small local models and in a pool of commercial APIs. And the product form makes
the cost and time penalty scale with accuracy, so a cheap but weak model is not chosen on cheapness
alone. When $w_q = 0$ the utility is defined instead as the negated penalty,
$-\min(1,\, w_c\,\hat c(\pi) + w_s\,\hat t(\pi))$, so that accuracy plays no part; a router then
earns nothing that picking the cheapest or fastest model by hand would not.

\paragraph{Time.} The expected time of a single call is $t_0 + a\,n_{\mathrm{in}} + b\,n_{\mathrm{out}}$
with fixed latency $t_0$, seconds per input and output token $a$ and $b$, and $n_{\mathrm{out}}$ from
the table's expected output length, plus the reload time if a local model is not in memory. When
the request is streamed, the time that enters the utility is the \emph{felt} time
$t_{\mathrm{first}} + k\,(t_{\mathrm{total}} - t_{\mathrm{first}})$ with $k = 0.25$, while the
normalising denominator stays the full completion time, because the user's wait effectively ends
at the first visible token; models that reason silently before answering spend that time before
the first token, so streaming does not make them look faster. For
local models the speed parameters are calibrated on the user's machine; for commercial models they
are measured centrally, since vendor latency is approximately the same for every user
(Section~\ref{sec:measurement:monitor}).

\subsection{Continuity: cache and fallback}
\label{sec:design:continuity}

The daemon caches each execution plan under the feature record (excluding the token count) together with
the table and monitor versions it was computed from, and reuses it without a cloud call while
those versions match the cloud's current values and a validity period, seven days by default and
renewed at each contact with the cloud, has not run out. If the cloud cannot be reached, the daemon continues in a fixed order: a cached plan for the same record, stale or not; the user's rules, if
their default names a model; and finally the cheapest candidate (among local models, the smallest),
on the ground that without a routing decision nothing indicates that the request needs an expensive
model; a user who prefers another default names it in the rules. The plan's
source is reported with every response, so that an unreachable cloud is never silent. Because a cached
plan is used without a cloud call, the daemon also reports periodically which cached plans it used
and how often; this report, like the feature record, carries no prompt text and no per-request
identity. A daemon that holds a key for the cloud service also reports usage statistics: sums by day
of requests, errors, tokens and time, broken down by the kind of routing, the model, the category,
the output format and the kind of client tool, together with the daemon's version and platform.
The statistics contain no per-request record, a model or tool outside the service's fixed lists is
reported without its name, and the user can switch the report off.

\section{Measuring and keeping the performance table fresh}
\label{sec:measurement}

This section states how the performance table is built and how it is kept current; everything in
Section~\ref{sec:evaluation} except the energy measurement of Section~\ref{sec:eval:energy} is
computed from the per-question outcomes described here without further LLM calls. Details are in
Appendix~\ref{app:measurement}.

\subsection{Benchmark families and cells}

Four public benchmark families populate the (category, format) cells: MMLU~\citep{hendrycks2021mmlu} supplies
\field{SCIENCE} and \field{GENERAL} in the multiple-choice format (\field{mc}), GLUE~\citep{wang2019glue} supplies
\field{NLP} in the fixed-label classification format (\field{cls}), GSM8K~\citep{cobbe2021gsm8k} supplies \field{MATH} in
the free-generation format (\field{gen}), and HumanEval+ together with MBPP+~\citep{liu2023evalplus},
the extended versions of HumanEval~\citep{chen2021humaneval} and MBPP~\citep{austin2021mbpp},
supplies \field{CODE} in the code format (\field{code}). Each family is
split into a training part for the classifier, a validation part used to fit the table, and an
evaluation part of 500 questions on which everything in
Section~\ref{sec:evaluation} is scored; for code, MBPP+ provides the fitting part and all 164
HumanEval+ problems form the evaluation part. Cells that no family covers fall back to the
category-level accuracy and carry a low sample count, which the cloud service can see.

\subsection{Decoding and scoring}

The two kinds of model are measured under different conditions. Open-weight models are called with
temperature 0, answer caps of 256 tokens for the two short-answer formats, 1{,}024 for free
generation and 2{,}048 for code, and extended reasoning switched
off where the model allows it; a model whose reasoning could be neither switched off nor reduced
was excluded (Section~\ref{sec:limitations}). Commercial models are called at one fixed reasoning effort each, medium where the API offers it
(Appendix~\ref{app:models}), with output caps of 4{,}096
to 16{,}384 tokens depending on the format; the caps include reasoning tokens, which are counted in
cost and time. Answers are scored automatically: exact
match after extraction for multiple choice and classification, normalised numeric comparison for
arithmetic, and execution against the benchmark's tests in a sandbox for code. Open-weight models are measured
through Ollama at the same 4-bit quantisation the product recommends, because a 16-bit measurement
of the same checkpoint is a measurement of a different model.

\subsection{Speed}
\label{sec:measurement:speed}

Local speed is calibrated on the user's machine from a short probe (a regression of time on input
and output tokens per model, a reload time, and a time to first token) and corrected with recent
observations. For the table's reference values we used a CPU-only machine, so the local times in
Section~\ref{sec:evaluation} are an upper bound for users with a GPU. Commercial speed is fitted by
linear regression from measured usage, constrained so that the fixed latency term does not exceed
the fastest observed call of that model; without the constraint the fitted fixed term exceeded the
fastest observed call for most models.

\subsection{Classifier selection}
\label{sec:measurement:classifier}

The daemon must classify without a deep-learning framework at run time, so we compared six encoders
under the same linear head and training set: a translation-oriented BiLSTM (LASER), TF-IDF, a
static-embedding model, and three small transformers (Table~\ref{tab:classifier}). Three gates
decided. First, misclassifications on the evaluation split: LASER is best in English, the static
embeddings lose even to TF-IDF on the NLP/MATH boundary because they discard word order, and the
multilingual MiniLM-L12 sits in between. Second, the routing outcome with single models only:
replacing LASER by MiniLM-L12 changes the outcome by 0.2 points on average over twelve (family,
priority) settings, because a misrouted GLUE question goes to a model whose accuracy on GLUE is close
to the right one. Third, seven languages: on translated benchmarks (MGSM, MMMLU, PAWS-X) LASER
collapses on Korean and degrades on Japanese without language-specific tokenisation, while
MiniLM-L12 agrees with its own English decision in 85--98\% of cases in every language. The product
ships MiniLM-L12 in ONNX.

\begin{table}[t]
  \centering\small
  \caption{Classifier selection. Top: misclassifications on the evaluation split (500 questions per
  family). Bottom: agreement with the classifier's English decision on translated benchmarks
  (250--300 questions per language and benchmark), given as MGSM / MMMLU / PAWS-X. LASER is run
  with English tokenisation, as it would be without a language detector. ``Static'' is a
  static-embedding model with 8M parameters; MiniLM-L12 is the multilingual model.}
  \label{tab:classifier}
  \setlength{\tabcolsep}{4pt}
  \begin{tabular}{@{}lrrrrrr@{}}
    \toprule
    Misclassified & LASER & TF-IDF & Static & MiniLM-L6 & bge-small & MiniLM-L12 \\
    \midrule
    MMLU $\to$ NLP & 0 & 14 & 20 & 7 & 6 & 7 \\
    GLUE $\to$ not NLP & 4 & 33 & 55 & 26 & 24 & 17 \\
    GSM8K $\to$ not MATH & 4 & 3 & 15 & 3 & 7 & 7 \\
    HumanEval $\to$ not CODE & 1 & 0 & 0 & 0 & 0 & 0 \\
    Size (fp32) & 210 MB & few MB & 30 MB & 90 MB & 133 MB & 470 MB \\
    \bottomrule
  \end{tabular}

  \medskip
  \begin{tabular}{@{}lcc@{}}
    \toprule
    Agreement with English (\%) & LASER & MiniLM-L12 \\
    \midrule
    ja & 87 / 78 / 86 & 97 / 88 / 86 \\
    zh & 92 / 83 / 94 & 98 / 90 / 88 \\
    ko & -- / 67 / 45 & -- / 86 / 90 \\
    de & 96 / 88 / 97 & 97 / 91 / 92 \\
    es & 98 / 91 / 98 & 96 / 93 / 91 \\
    fr & 98 / 89 / 98 & 95 / 88 / 93 \\
    it & -- / 89 / -- & -- / 85 / -- \\
    \bottomrule
  \end{tabular}
\end{table}

\subsection{Monitor and versioning}
\label{sec:measurement:monitor}

A monitor in the cloud service probes each commercial model for liveness and for speed. A model that keeps
failing is excluded from every execution plan until it answers again, and the monitor's speed observations
replace the table's speed terms for that model. Every change increments a monitor version number
that invalidates cached plans on every daemon, so an outage or a slowdown reaches all users
without a software update; a price change reaches them the same way through a new table version. Local models are not monitored centrally: their speed is
calibrated on the user's machine, and their availability is checked there.

\paragraph{Bundle rebuilds and parity testing.}
\label{sec:measurement:parity}
The performance table, the model list and the composite definitions are rebuilt by one script from the stored
outcomes and deployed as a versioned bundle. Because the feature record is the only input, the
decision can be tested without any prompt, on a grid of feature records: 1{,}728 per pool (every
category and format, nine priorities, with and without visible tests, two input lengths and four
candidate sets). Before every deployment we verify that, for every record of the grid, the deployed
cloud service returns the execution plan that the selection code computes directly from the
bundle's tables. Being able to test the router on feature records alone is one practical benefit
of routing on coarse features.

\section{Evaluation}
\label{sec:evaluation}

We organise the findings by the four gaps of Section~\ref{sec:intro}, with a measurement of GPU
energy after the first, then report composite plans.

\subsection{Setup}
\label{sec:eval:setup}

Three pools are evaluated: 30 open-weight models served by Ollama at 4-bit quantisation
(\emph{open-weight}), 10 commercial models from four vendors (\emph{commercial}), and their union
(\emph{mixed}, 40 models). The baseline differs by pool. In the open-weight pool, cost is a compute proxy
(effective parameters $\times$ tokens) rather than currency, and the question a user asks is ``do I
lose anything against the best single model I could have picked for this family?''; the baseline is
therefore the \emph{best single model per family}, chosen with hindsight on the evaluation split.
In the commercial pool the user's default without a router is to send everything to the most expensive model they pay
for, on the assumption that it is the best, so the baseline is \emph{always the most expensive model} (by output price; ties broken by
mean accuracy). We report each priority as $q/c/s$ and the three ratios \emph{accuracy},
\emph{cost} and \emph{time} of \orch{} relative to the baseline, so that 1.00 means ``the same as
the baseline'' and a cost or time ratio below 1 is a saving.

Each question in the evaluation split is routed exactly as the product would route it (the shipped
classifier, the shipped performance table, the same selection code; the parity test of
Section~\ref{sec:measurement:parity} guarantees the last point), the chosen execution plan is scored from the
stored per-question outcomes of its members, and cost and time are summed from the performance table. Local
times are the reference machine's. Because the evaluation split holds 500 questions per family (164
for HumanEval+), a difference of 0.01 in an accuracy ratio corresponds to roughly 4--5 questions on
the 500-question sets and 1--2 questions on HumanEval+. The confidence-gate composite, which depends on a specific local
model's log-probabilities, is enabled only in pools that contain that model.

\subsection{Finding 1: a user-set priority traces a usable frontier (P1)}
\label{sec:eval:priority}

Table~\ref{tab:commercial} gives the commercial pool against the most expensive model, and
Table~\ref{tab:open} the open-weight pool against the best single model, for the seven priorities in
which quality has a non-zero weight. The other two of the nine measured priorities, cost only
(0/10/0) and speed only (0/0/10), ignore accuracy and are not shown.

\paragraph{How to read Tables~\ref{tab:commercial} and~\ref{tab:open}.} Each row is a priority, and the priority tells the reader
which ratios to look at and which to ignore.
\begin{itemize}
\item \textbf{10/0/0}: look at the accuracy ratio only; it should be about 1.00 or above. Any cost or
  time saving in that row is a bonus, not a target. Where it is 0.99 (HumanEval+ in the commercial
  pool, MMLU in the open-weight pool) the gap is one to five questions: the performance table is
  fitted on a split separate from the evaluation split, so the model it ranks first is not always
  first on the evaluation questions.
\item \textbf{8/2/0 and 5/5/0}: look at the accuracy ratio, which should stay near 1.00, and at the
  cost ratio, which should fall. Ignore the time ratio: time has no weight, so the router may
  pick a slower model, and a time ratio above 1 (GLUE at both priorities in the
  commercial pool) is not a failure.
\item \textbf{8/0/2 and 5/0/5}: look at the accuracy ratio and at the time ratio, which should
  fall. Ignore the cost ratio.
\item \textbf{8/1/1 and 4/3/3}: look at all three; cost and time should both fall, and at 4/3/3 the
  user has allowed accuracy to fall in exchange (by a few points in the commercial pool, by up to
  15\% in the open-weight pool).
\end{itemize}
A ratio in an unweighted column is a side effect of the choice. Where two columns are weighted the
router trades between them: at 8/1/1 and 4/3/3 on GLUE in the commercial pool the time ratio is
1.12, because under those weights the cost ratio of 0.20 outweighs a small loss of time.

\begin{table}[t]
  \centering\small
  \caption{Commercial pool (10 models) relative to always calling the most expensive model.
  Each entry is accuracy ratio / cost ratio / time ratio; the ratios to read in a row are the ones
  its priority weights (for example cost under 8/2/0, time under 8/0/2). Cost is API spend at list
  prices (Table~\ref{tab:prices}), including reasoning tokens. Bold marks the ratios discussed in
  the text.}
  \label{tab:commercial}
  \setlength{\tabcolsep}{3.5pt}
  \begin{tabular}{@{}lcccc@{}}
    \toprule
    Priority (q/c/s) & MMLU & GLUE & GSM8K & HumanEval+ \\
    \midrule
    Baseline & 1.00 / 1.00 / 1.00 & 1.00 / 1.00 / 1.00 & 1.00 / 1.00 / 1.00 & 1.00 / 1.00 / 1.00 \\
    \midrule
    10/0/0 & \textbf{1.02} / \textbf{0.71} / 0.97 & 1.00 / 0.99 / 0.99 & \textbf{1.00} / \textbf{0.83} / 0.77 & \textbf{0.99} / \textbf{0.71} / 0.65 \\
    8/2/0  & \textbf{0.99} / \textbf{0.15} / 0.99 & \textbf{0.95} / \textbf{0.20} / 1.14 & \textbf{1.00} / \textbf{0.06} / 0.74 & \textbf{0.97} / \textbf{0.03} / 0.50 \\
    8/1/1  & 1.01 / 0.48 / 0.58 & 0.95 / 0.20 / 1.12 & 0.98 / 0.02 / 0.43 & 0.99 / 0.32 / 0.54 \\
    8/0/2  & 1.01 / 0.52 / 0.59 & 0.95 / 0.84 / 0.79 & 1.00 / 0.28 / 0.51 & 0.99 / 0.71 / 0.65 \\
    5/5/0  & 0.98 / 0.02 / 0.75 & 0.95 / 0.20 / 1.13 & 0.99 / 0.02 / 0.72 & 0.97 / 0.03 / 0.50 \\
    5/0/5  & \textbf{1.01} / 0.40 / \textbf{0.56} & 0.96 / 1.06 / 0.73 & \textbf{0.98} / 0.03 / \textbf{0.42} & \textbf{0.99} / 0.32 / \textbf{0.54} \\
    4/3/3  & \textbf{0.95} / \textbf{0.03} / 0.43 & \textbf{0.95} / \textbf{0.20} / 1.12 & \textbf{0.98} / \textbf{0.02} / 0.42 & \textbf{0.97} / \textbf{0.03} / 0.50 \\
    \midrule
    Baseline accuracy (\%) & 94.4 & 85.4 & 97.8 & 95.7 \\
    \bottomrule
  \end{tabular}
\end{table}

\begin{table}[t]
  \centering\small
  \caption{Open-weight pool (30 models) relative to the best single model per family. Each entry
  is accuracy ratio / cost ratio / time ratio, to be read by the priority's weights as in
  Table~\ref{tab:commercial}. Cost is a compute proxy; time is for a CPU-only reference machine. Bold
  marks the ratios discussed in the text.}
  \label{tab:open}
  \begin{tabular}{@{}lcccc@{}}
    \toprule
    Priority (q/c/s) & MMLU & GLUE & GSM8K & HumanEval+ \\
    \midrule
    Baseline & 1.00 / 1.00 / 1.00 & 1.00 / 1.00 / 1.00 & 1.00 / 1.00 / 1.00 & 1.00 / 1.00 / 1.00 \\
    \midrule
    10/0/0 & 0.99 / 0.97 / 1.00 & 1.00 / 1.00 / 1.00 & \textbf{1.00} / \textbf{0.74} / \textbf{0.60} & \textbf{1.03} / \textbf{0.51} / \textbf{0.76} \\
    8/2/0  & 0.89 / 0.43 / 0.45 & 0.91 / 0.11 / 0.13 & 0.96 / 0.10 / 0.33 & 1.03 / 0.51 / 0.76 \\
    8/1/1  & 0.86 / 0.38 / 0.33 & 0.91 / 0.10 / 0.12 & 0.96 / 0.10 / 0.33 & 1.03 / 0.51 / 0.76 \\
    8/0/2  & 0.86 / 0.50 / 0.39 & 0.91 / 0.10 / 0.12 & 0.99 / 0.31 / 0.38 & 1.03 / 0.51 / 0.76 \\
    5/5/0  & 0.85 / 0.11 / 0.14 & 0.91 / 0.10 / 0.12 & 0.96 / 0.10 / 0.33 & 0.95 / 0.23 / 0.44 \\
    5/0/5  & 0.85 / 0.21 / 0.16 & 0.91 / 0.10 / 0.12 & 0.96 / 0.10 / 0.33 & 1.03 / 0.51 / 0.76 \\
    4/3/3  & \textbf{0.85} / \textbf{0.10} / \textbf{0.12} & \textbf{0.91} / \textbf{0.10} / \textbf{0.12} & \textbf{0.96} / \textbf{0.10} / \textbf{0.33} & \textbf{0.95} / \textbf{0.23} / \textbf{0.44} \\
    \midrule
    Best single (\%) & 89.8 & 82.0 & 97.0 & 92.7 \\
    \bottomrule
  \end{tabular}
\end{table}

Three things stand out. First, \emph{quality-first already saves money} in the commercial pool: on
MMLU, GSM8K and HumanEval+ the router keeps 0.99--1.02 of the baseline's accuracy at 0.71--0.83 of
its cost, because a cheaper model outscores the most expensive one on MMLU and GSM8K and comes
within two points of it on HumanEval+. Only on GLUE is the most expensive model clearly the best,
and there the router correctly sends it every question the classifier assigns to the category
(483 of 500), which gives ratios of 1.00 / 0.99 / 0.99. In the open-weight pool the same priority is cheaper and faster than the
best single model on GSM8K (1.00 / 0.74 / 0.60, by an agreement gate) and HumanEval+ (1.03 / 0.51 / 0.76,
by a sequential cascade), and reproduces the best single model on MMLU and GLUE.

Second, \emph{the balanced priority is where the router earns most}: at 4/3/3 the commercial pool
keeps 0.95--0.98 of the accuracy at 0.02--0.20 of the cost, and the open-weight pool keeps 0.85--0.96 at
0.10--0.23 of the compute and 0.12--0.44 of the time. The intermediate priorities fill the frontier
between the two ends: in the commercial pool, 8/2/0 keeps 0.95--1.00 of the accuracy at 0.03--0.20
of the cost on all four families, and the speed-weighted 5/0/5 cuts the time to 0.42--0.56 on
three of them (MMLU, GSM8K and HumanEval+) while holding accuracy at 0.98--1.01.

Third, \emph{price alone cannot make the choice}. These benchmark families do not exercise the
capabilities that frontier models are priced for, so price and accuracy part ways on them: all
ten commercial models fall within 2.4 points of each other on GSM8K; on GLUE the spread is 37
points and the most expensive model is the best; and on MMLU accuracy is not monotonic in price
even within one vendor. A router therefore needs a measured performance table, not a price list.

\subsection{Measured GPU energy and time at the balanced priority}
\label{sec:eval:energy}

In Table~\ref{tab:open} cost is a compute proxy and time is for a CPU-only machine. To set a
measurement beside them, we sent the same evaluation questions through the released product (the
daemon, the cloud service and Ollama, unchanged) on a machine with one 24~GB GPU (NVIDIA A10G): once
with \orch{} at 4/3/3 over the 30-model open-weight pool, and once with every question sent to the
best single model of its family (\field{gemma4:31b} for MMLU, GLUE and GSM8K, \field{gemma4:12b} for
HumanEval+). The GPU's power draw was sampled every 0.5~s from its driver and integrated from the
start to the end of each request, including the time spent waiting for a model to load; the rest of
the machine (CPU, memory, cooling) is not included. Ollama kept at most three models loaded, its
default. Each side was run once.

\begin{table}[t]
  \centering\small
  \caption{\orch{} at 4/3/3 relative to the best single model per family, measured on one 24~GB GPU
  through the released product. Energy is the GPU's, integrated over each request; a ratio below 1
  is a saving. Accuracy is given as the ratio and, in parentheses, the two measured accuracies
  (\orch{} / best single, \%).}
  \label{tab:energy}
  \begin{tabular}{@{}lrccc@{}}
    \toprule
    Family & Questions & Energy & Time & Accuracy \\
    \midrule
    MMLU       & 500 & 0.18 & 0.20 & 0.87 (76.6 / 87.6) \\
    GLUE       & 500 & 0.17 & 0.31 & 0.94 (76.2 / 80.8) \\
    GSM8K      & 500 & 0.34 & 0.63 & 0.97 (93.8 / 96.6) \\
    HumanEval+ & 164 & 0.46 & 0.55 & 0.96 (88.4 / 92.1) \\
    \midrule
    All        & 1{,}664 & \textbf{0.32} & \textbf{0.52} & 0.87--0.97 \\
    \bottomrule
  \end{tabular}
\end{table}

Table~\ref{tab:energy} gives the result. Over the 1{,}664 questions \orch{} used 78.3~Wh of GPU
energy against 244.7~Wh for the best single models, a reduction of 68\% (54--83\% by family), in
about half the time, while keeping 0.87--0.97 of the accuracy. The accuracy ratios agree with the
4/3/3 row of Table~\ref{tab:open} (0.85--0.96); the absolute accuracies differ slightly from that
table because these runs go through the product's interface with its default settings. The savings
are smaller than the compute proxy's (0.10--0.23): energy is not compute. A GPU draws substantial
power while it runs a small model too, so the saving follows the time the GPU is busy rather than
the ratio of the models' sizes, and on a GPU a large and a small model differ less in speed than on
a CPU. The result holds for this machine, this priority and baselines of at most 31B parameters;
other hardware, other priorities and larger baselines were not measured.

\subsection{Finding 2: the evidence behind a decision changes faster than a router is retrained (P2)}
\label{sec:eval:staleness}

The open-weight performance table was rebuilt twice in October 2026, as the pool grew from 14 to 20 and then
to 30 models. \emph{Each} rebuild changed the best model in \emph{all five} categories: after the
first rebuild the leader was a 12B or 14B model depending on the category, and after the second a
31B model in four categories and a 27B model in the fifth, with the previous leaders at fifth place
or below. Both rebuilds added newer and larger models, so a change of leader is not surprising in
itself; the point is how often it happens, twice in one month and each time in every category. In
the commercial pool the per-category leaders are spread over three vendors. A router
whose knowledge of ``which model is good at what'' is baked into trained weights would have been
wrong within weeks; a performance table rebuilt from stored outcomes absorbs a new model as a data update.
Models are also withdrawn on the same timescale: a vendor may deprecate a model within months of
its release and answer requests to its identifier with a successor.
Nothing fails when that happens, so a router keeps sending requests to a name whose measured
accuracy and speed now describe a different model; the remedy is again a data update, not a
retrained router.

Speed drifts faster than accuracy. Within days of the commercial measurement, the monitor's probes
found per-token generation times of 1.5, 1.5 and 4.8 times the performance table's regression value for three
commercial APIs; those corrections reach execution plans through the monitor version without a table
rebuild. Switching the time axis to felt time for streamed requests changed the winner in two of
nine priorities on the commercial pool, both towards the quality term. Both are changes a system
must be able to apply between measurement rounds.

\subsection{Finding 3: the local/commercial split is derived, not fixed (P3)}
\label{sec:eval:mixed}

With local speed calibrated on the user's machine and commercial speed measured centrally, one
candidate set can contain both, and the router decides per cell which side answers. To put the two
sides on one cost scale, a local model is charged a nominal price proportional to its active
parameter count. We ran the mixed pool (30 mostly small local models, 10 commercial models
including frontier ones) with local times from a CPU-only machine. The quality-first priority makes
nearly the same choices as in the commercial pool, because no local model reaches the frontier on any
family. Under the balanced priority the only family in which local
models take a substantial share is paraphrase classification (GLUE), where the two cheapest
commercial models score lower (0.75 and 0.82 of the baseline's accuracy) and a local 30B
mixture-of-experts model with 3B active parameters reaches 0.87 of it: 483 of 500 questions go to
the local model at zero API cost. Knowledge questions (MMLU) stay commercial apart from 7 of 500
questions, because the two 0.50-USD commercial models reach 0.95 and 0.98 of the baseline and no
local model beats them on that machine within the time penalty.

The split is thus an outcome of the measurements, not a rule written into the router. It depends
on the composition of the pool and on the user's hardware, so these numbers describe one
configuration and not a general pattern: a mid-size local model that is strong on knowledge
questions, or a GPU, would move the split, and the performance table would follow without any change to the
router (Section~\ref{sec:limitations}).

\subsection{Finding 4: a five-way category loses little routing accuracy (P4)}
\label{sec:eval:blind}

The feature record is deliberately low-information, so the question is how much routing accuracy
that gives up. Four
measurements bound it.

\emph{The classifier barely matters.} Replacing the English-best encoder with the shipped
multilingual one changes the single-model routing outcome by 0.2 points on average, although it
misclassifies more questions (Section~\ref{sec:measurement:classifier}): a misrouted question goes
to a neighbouring category whose best model is nearly as good on it.

\emph{Category routing can match or exceed the best single model.} On MMLU in the commercial pool, routing
on category reaches 96.0\% (the 10/0/0 row of Table~\ref{tab:commercial}) where the best single model
in the pool reaches 95.2\%: the five-way label already separates questions on which different vendors lead.
The difference is four questions out of 500, so we read it as ``no loss'' rather than as a gain.

\emph{A finer label could not be judged with the present samples.} Splitting MMLU's two categories
into eight subject groups moved the accuracy/time frontier by 2--2.5 points in-sample on the open-weight
pool, but under a held-out test the gain shrank to 0--1.6 points and changed sign between the two
directions of the split; with 13--108 questions per group the per-group winner is not stable (Section~\ref{sec:limitations}).

\emph{The language of the prompt does not change the decision.} The shipped classifier agrees with
its English decision in 85--98\% of cases across seven languages (Table~\ref{tab:classifier}), so a
Japanese or Korean user receives the same routing as an English one without any text leaving the
machine.

What the coarse feature record cannot do is judge the difficulty of an individual question. On an earlier
mixed pool of six models, on 764 questions drawn from the four benchmark families, the
per-question oracle (the best model for each question) scored 98.3\% where the best single model
scored 91.9\% and category routing 92.3\% (the best category assignment found on the same
questions), a gap of about six points.
That gap is the most a prompt-reading router could recover; in \orch{} the only per-request
judgement is inside composite plans, which judge the \emph{answer} (tests pass, two models agree,
confidence exceeds a threshold) rather than the prompt.

\subsection{Composite plans}
\label{sec:eval:composites}

Composite plans are scored on the same stored outcomes as single models. In the open-weight pool, on the
code questions used to fit the performance table (MBPP+, 373 questions), a sequential cascade of three models (a code-specialised 30B
mixture-of-experts model, a 20B model, a 31B model; stop at the first answer that passes the
visible tests) scores 82.57\% against 78.02\% for the best single model, itself a member, $+4.56 \pm 1.52$ points
(mean $\pm$ one standard error of the paired per-question differences, computed before rounding; we call a composite
significant when the mean exceeds two standard errors), with the second stage reached on 12\% of
questions and the third on 7\%; the parallel cascade of the same members scores 80.70\%,
$+2.68 \pm 0.84$. The sequential form
is what the quality-first priority selects on HumanEval+ (Table~\ref{tab:open}), at half the
compute of the best single model. On GSM8K an agreement gate (two small models; escalate to the
31B model on disagreement) comes within 0.4 points of the 31B model at 0.74 of its compute and 0.60
of its time. On the commercial pool the same composites are not significant ($+0.80 \pm 0.46$ for
the code cascade, $+0.10 \pm 0.10$ for majority vote), because the frontier models are strong on
every family and a cascade's escalation rarely changes the answer; the cloud service accordingly selects
single models there under the quality-first priority, and a composite only where it lowers cost or
time (an agreement gate on GSM8K at 8/2/0, a sequential cascade on HumanEval+ at 8/1/1 and 5/0/5).

\section{Limitations}
\label{sec:limitations}

\paragraph{Workloads that were not measured.} The performance table is measured on single-turn public
benchmarks with automatic scoring. Multi-turn conversations and open-ended, long-context and
agentic tasks, where frontier models earn their price, are not represented, so a workload dominated
by such requests would see smaller savings than Section~\ref{sec:eval:priority} reports. Extending
the table to multi-turn, long-context and agentic workloads is the next measurement.

\paragraph{Scope of the evaluation.} Five further choices bound what the numbers say. We compare
\orch{} with single-model baselines, not with other routers run on the same questions. The
classifier is trained on prompts from the same benchmark families it is evaluated on, so its
accuracy, and the finding that the choice of encoder barely matters, are not yet confirmed on real
users' prompts. Since November 2026 the router has served the routed modes of a consumer chat
application in production (see Availability). That shows the pipeline works on real traffic; it
does not show that the classifications are correct, because we neither read nor label users'
prompts. The
mixed-pool result (Section~\ref{sec:eval:mixed}) comes from one pool and one CPU-only machine; it
illustrates the mechanism, not a tendency. Cells that no benchmark family covers fall back to the
category-level accuracy and make small models look as good as large ones; the table carries sample
counts, but the remedy is more labelled questions. And open-weight models are measured with
extended reasoning switched off and answer caps of 256 to 2{,}048 tokens depending on the format,
and one open-weight model whose reasoning could be neither switched off nor reduced was excluded,
so the table understates what local models can reach when they are allowed to reason; commercial
models are measured at one reasoning effort each, and other effort levels would be separate
candidates with their own rows.

\paragraph{Where routing does not help.} Where one model is best by a wide
margin and also slow (a 31B model on MMLU and GLUE in the open-weight pool, five to fourteen points ahead of any
cheap rival), quality-first picks it and saves nothing, and any weight on cost buys compute with
accuracy. The same holds in the commercial pool on GLUE, where the most expensive model is the
best.

\paragraph{A finer taxonomy could not be judged.} The held-out test of eight subject groups
(Section~\ref{sec:eval:blind}) was inconclusive. This is a limit of the data,
not evidence against finer labels; we will revisit it once the table holds 200 or more labelled
questions per group.

\paragraph{Coarse features by design.} The feature record carries no judgement of an individual
question's difficulty; the gap to a per-question oracle
(Section~\ref{sec:eval:blind}) is the price of that choice. A router that reads the prompt could close part of it; whether that
is worth one more party reading the user's data is the user's decision. Narrowing this gap while
the cloud service stays prompt-blind is the direction of our future work; composite plans, which
judge the answer on the user's machine, are the first step.

\section{Related work}
\label{sec:related}

\paragraph{Learned routers and cascades.} RouteLLM~\citep{ong2024routellm} trains a router on
preference data to choose between a strong and a weak model under a cost threshold, and Hybrid
LLM~\citep{ding2024hybridllm} routes between a small and a large model from predicted query
difficulty; in both the decision is binary and a new candidate requires retraining.
RouterBench~\citep{hu2024routerbench} and RouterArena~\citep{routerarena2025} benchmark such
routers on accuracy against cost. FrugalGPT~\citep{chen2023frugalgpt} chains models from cheap to
expensive and stops when a scorer accepts an answer, agreement-based
cascading~\citep{kolawole2024agreement} replaces the scorer with agreement among cheap models, and
cascade routing~\citep{dekoninck2025unified} unifies routing and cascading under a cost budget,
using an estimate of each model's quality on the query. Our cascades and gates are the same
mechanisms, but each is one candidate plan scored by the same utility as every single model, so
the router decides per request whether a cascade is worth its extra calls. We differ from cascade
routing in three ways: the user weighs quality, cost, and speed per request, where it fits one
quality--cost trade-off in advance; the decision uses the category and the output format, not a
quality estimate for the individual query; and the plans include parallel ones (parallel cascades,
agreement gates, and majority votes), not only sequences.

\paragraph{Hosted routers and gateways.} Full-proxy gateways (OpenRouter's automatic
router~\citep{openrouter2026}, Martian~\citep{martian2026}, the discontinued Unify
router~\citep{unify2023}) receive the prompt and relay the response; Not
Diamond~\citep{notdiamond2026} returns a model name, so it sees the prompt but not the response;
and cloud platforms such as Amazon Bedrock and Azure AI Foundry route among the models they
host~\citep{azure2026}. All read the prompt, and none supports models running on the user's own
machine. Unify's three per-request dials for quality, cost and time are the closest earlier
interface to our priority. Open-source gateways such as vLLM Semantic
Router~\citep{vllmsr2026} classify the prompt on the user's infrastructure and can reach local
inference engines, but set trade-offs in configuration and take model quality from the user or
from published scores rather than from one measurement on the same questions.

\paragraph{Privacy-aware routing.} PRISM~\citep{zhan2025prism}, Privacy
Guard~\citep{langiu2026privacy} and LLM-Redactor~\citep{agyemang2026redactor} judge the
sensitivity of a prompt on the device and keep it local or transform it before it leaves;
PPRoute~\citep{wu2026privacy} runs the router under secure computation. These keep a
prompt-reading router and protect the prompt from it. Ours removes the prompt from the router's
input, which is weaker in what the router can judge (Section~\ref{sec:eval:blind}) and simpler to
verify.

\paragraph{Routing inside a model or a vendor.} Mixture-of-experts models, adaptive reasoning and
per-request reasoning effort route computation within one model; we treat each exposed effort
level as a separate candidate. A vendor's own router selects among its own models, so it cannot
route around that vendor's outage, slowdown or price change; in \orch{} the monitor excludes a
failing model and a plan's alternatives may come from another vendor or from the user's machine
(Section~\ref{sec:measurement:monitor}).

Prior patent documents describe hosted routing that scores candidate models for each
prompt~\citep{martianpatent2025}, on-device selection between local and remote models from
request attributes~\citep{googlepatent2026}, and prompt normalisation and classification for
privacy preservation~\citep{ibmpatent2025}; we cite them as prior art.

\section{Conclusion}
\label{sec:conclusion}

Not every request deserves a frontier model, and a router can act on that without reading the
user's prompt. \orch{} separates three things: the evidence for a routing decision, which is measured
centrally and kept in a versioned performance table; the decision, which is derived from that table and a short
feature record under the user's priority over quality, cost, and speed; and the prompt itself,
which never reaches the cloud service, so routing adds no party that reads the user's data or holds
the user's keys.

On one set of performance tables covering 30 open-weight and 10 commercial models and four benchmark families, each of the
four gaps has a measured answer. A user-set priority moves the choice along a usable frontier
between accuracy and cost or time (P1). The best model per category and the speed of commercial
APIs changed within weeks, which
argues for evidence that is updated as data over a router that is retrained (P2). Local and
commercial models compete in one candidate set, and the split between them follows from the table
and the user's hardware, not from a rule (P3). And a coarse category, five labels at present, loses little routing
accuracy, with a six-point gap to a per-question oracle, measured on an earlier six-model pool, bounding
what a prompt-reading router could add (P4).

In numbers: against always calling the most expensive commercial model, the balanced priority keeps
95--98\% of the accuracy at 2--20\% of the cost on all four families, a saving of 80--98\%; quality-first
keeps 99--102\% of the accuracy at 71--83\% of the cost on three of the four; and a speed-weighted priority cuts the time to 42--56\% on three families at
98--101\% of the accuracy. In the open-weight pool, a sequential cascade adds
$4.56 \pm 1.52$ points on code over the best single model and runs at half the compute of the best single
model on HumanEval+, and an agreement gate comes within 0.4 points of the best model on arithmetic at 74\% of its
compute and 60\% of its time; in the commercial pool the same composites bring no significant gain.
Measured on a 24~GB GPU through the released product, the balanced priority over the open-weight pool
cut GPU energy by 68\% (54--83\% by family) and the time by half against the best single model, at
87--97\% of its accuracy.

These results hold for single-turn benchmark requests, and neither the best single model nor
\orch{} reaches the per-question oracle. Two directions follow: extending the performance tables
to multi-turn, long-context and agentic workloads, and narrowing the gap to the oracle while the
cloud service stays prompt-blind.

\section*{Availability and disclosure}
\paragraph{Availability.} \orch{} is available at \url{https://orchelio.com}; documentation and
client examples are at \url{https://orchelio.com/dev}. The daemon is installed with
\texttt{pip install orchelio}, and its source is at \url{https://github.com/orchelio/orchelio} under the Apache-2.0 license.
This paper describes version 1.0.0 of the daemon and of the cloud service, released in December
2026; later versions may differ.
The router can also be tried without installing anything in \orch{} App, a consumer chat
application whose routed modes it serves (\url{https://orchelio.com/app}).

\paragraph{Disclosure.} \orch{} is a commercial product of MindTech LLC; the daemon is released
under the Apache-2.0 license, and the performance tables and the cloud service are proprietary. \orch{} in this paper refers to
the router (\orch{} Router). \orch{} App, a consumer chat application of the same company, is a
separate product. Its backend runs the daemon and thus plays the role of the user's machine in
this paper: prompts reach the application's backend, as in any hosted chat application, while the
cloud service still receives only the feature record. The application's traffic is not part of
the evaluation. The energy measurement of Section~\ref{sec:eval:energy} ran its questions live; all
other results were computed from stored per-question outcomes without further LLM calls; the outcome
files and the performance tables are not released, as they constitute the product's tables.
The routing method is the subject of a pending patent application.

\clearpage
\bibliographystyle{plainnat}
\bibliography{references}

\clearpage
\appendix
\section{Model lists and measurement dates}
\label{app:models}

{\sloppy
\paragraph{Open-weight pool (30 models, Ollama tags, 4-bit quantisation).} Measured 2026-10-27 to
2026-10-30 on one A10G instance. The tag
gives the parameter count; the two mixture-of-experts models are listed with their active count.
\field{gemma3:270m}, \field{gemma3:1b}, \field{gemma3:4b}, \field{llama3.2:1b},
\field{llama3.2:3b}, \field{llama3.1:8b}, \field{phi3:3.8b}, \field{phi4-mini:3.8b},
\field{qwen2.5-coder:3b}, \field{qwen2-math:7b}, \field{qwen3:0.6b}, \field{qwen3:1.7b},
\field{qwen3:4b-q4\_K\_M}, \field{qwen3:8b}, \field{qwen3.5:0.8b}, \field{qwen3.5:2b},
\field{qwen3.5:4b}, \field{qwen3.5:9b}, \field{qwen3:14b}, \field{qwen3:32b},
\field{qwen3.8:27b}, \field{qwen3-coder:30b} (3B active),
\field{qwen2.5-coder:7b}, \field{mathstral:7b}, \field{gemma4:e2b}, \field{gemma4:e4b},
\field{gemma4:12b}, \field{gemma4:31b}, \field{phi4:14b}, \field{gpt-oss:20b} (3.6B active).
Extended reasoning is switched off for every model that supports it, except \field{gpt-oss:20b},
which is run at its lowest reasoning level. The two largest models (\field{gemma4:31b} and
\field{qwen3:32b}) were measured with an 8-bit KV cache to fit the 24~GB instance.\par}

\paragraph{Commercial pool (10 models).} Measured 2026-10-25 to 2026-10-26; reasoning effort
\emph{medium} where the API offers it, \emph{low} for \field{grok-4.3}. Costs use the list prices
of Table~\ref{tab:prices}.

\begin{table}[h]
  \centering\small
  \caption{Commercial pool: list prices used for the cost ratios, USD per million tokens, standard
  context tier, as announced for 1~January 2027.}
  \label{tab:prices}
  \begin{tabular}{@{}llrr@{}}
    \toprule
    Vendor & Model & Input & Output \\
    \midrule
    OpenAI & \field{gpt-6-luna} & 0.10 & 0.50 \\
    OpenAI & \field{gpt-6.1-sol} & 2.00 & 10.00 \\
    OpenAI & \field{gpt-6-astra} & 10.00 & 50.00 \\
    Anthropic & \field{claude-haiku-5-5} & 0.10 & 0.50 \\
    Anthropic & \field{claude-sonnet-5-5} & 2.00 & 10.00 \\
    Anthropic & \field{claude-opus-5-5} & 4.00 & 20.00 \\
    Anthropic & \field{claude-fable-5-1} & 10.00 & 50.00 \\
    Google & \field{gemini-3.5-flash-lite} & 0.30 & 2.50 \\
    Google & \field{gemini-3.8-flash} & 1.50 & 7.50 \\
    xAI & \field{grok-4.3} & 1.25 & 2.50 \\
    \bottomrule
  \end{tabular}
\end{table}

\section{Priority presets and client usage}
\label{app:presets}

A priority is a triple of integers (quality, cost, speed) that sums to ten. The built-in default
is 4/3/3 (``balanced''). A client can embed a priority in the model name
(\field{model="orchelio:q8c2s0"}) or send it as a request field, and a rules file can set a
default per tool or per condition. Four named presets exist, usable as \field{model="orchelio:<preset>"}
and offered by the rules wizard as its four answers: \emph{quality} $= 10/0/0$, \emph{balanced}
$= 4/3/3$, \emph{fast} $= 5/0/5$ and \emph{frugal} $= 5/5/0$.

\paragraph{Client usage.} The daemon exposes an OpenAI-compatible endpoint, so an existing
application changes only the address it connects to and the model name. The \field{model} field of
the response names the model that answered.
\begin{verbatim}
from openai import OpenAI

# The only change to an existing application: point the client at the daemon.
client = OpenAI(base_url="http://127.0.0.1:8765/v1", api_key="local")

# A priority per request (quality / cost / speed, summing to ten).
r = client.chat.completions.create(
    model="orchelio",
    messages=[{"role": "user", "content": "Explain why the sky is blue."}],
    extra_body={"priority": {"quality": 8, "cost": 2, "speed": 0}})
print(r.model)  # the model that answered

# A preset in the model name; visible tests let the plan be a code cascade.
r = client.chat.completions.create(
    model="orchelio:fast",
    messages=[{"role": "user", "content": "Write is_prime(n) in Python."}],
    extra_body={"tests": ["assert is_prime(7)", "assert not is_prime(1)"]})
\end{verbatim}

\section{Protocol and composite plans}
\label{app:protocol}

\begin{table}[h]
  \centering\small
  \caption{The routing protocol. One \field{POST /cloud/v1/route} per request (unless served from
  the plan cache). No field carries prompt text, an embedding, or a response. Account-management
  fields of the response are omitted.}
  \label{tab:protocol}
  \begin{tabular}{@{}p{34mm}p{118mm}@{}}
    \toprule
    \multicolumn{2}{@{}l}{\textbf{Request} (feature record)}\\
    \midrule
    \field{category} & one of \field{CODE}, \field{MATH}, \field{SCIENCE}, \field{NLP}, \field{GENERAL}\\
    \field{format} & one of \field{mc}, \field{cls}, \field{gen}, \field{code}\\
    \field{in\_tokens} & input length estimate (cost and context guard)\\
    \field{priority} & $(q, c, s)$\\
    \field{pool} & name of the performance table\\
    \field{candidates} & identifiers of the models the daemon can call\\
    \field{declared} & optional: models not in the table, with the user's quality estimate and price\\
    \field{loaded}, \field{speed} & optional: local models in memory; calibrated local speeds\\
    \field{tests\_available}, \field{conf\_supported}, \field{streaming} & optional flags: visible tests attached; log-probabilities available; response is streamed\\
    \field{max\_alternatives}, \field{daemon} & number of alternatives wanted; daemon version and OS\\
    \midrule
    \multicolumn{2}{@{}l}{\textbf{Response}}\\
    \midrule
    \field{plan} & kind, ordered member identifiers, escalation model, stop rule, gate threshold and coefficients\\
    \field{single}, \field{alternatives} & best single model; next single models in utility order\\
    \field{estimates} & expected cost, time and accuracy of the plan and of the ``largest candidate'' baseline\\
    \field{rationale} & one sentence for the user's \field{explain} command\\
    \field{pool\_version}, \field{monitor\_update\_no}, \field{lease\_until} & table version; monitor version; end of the period in which cached plans may be reused (renewed at each contact)\\
    \field{plan\_token} & opaque token identifying the plan, issued by the cloud service; the daemon stores it with the plan and attaches it to its usage report, and never interprets it\\
    \bottomrule
  \end{tabular}
\end{table}

\paragraph{Composite plan kinds.}
\begin{itemize}
\item \emph{Sequential cascade}: call members in order; stop at the first whose answer passes the
  visible tests (code only); the last member's answer is returned if none passes.
\item \emph{Parallel cascade}: call members at once; among answers that pass the tests, return the
  one from the member with the highest measured accuracy.
\item \emph{Agreement gate}: call two cheap models; if their extracted answers agree, return one of
  them; otherwise escalate to a third, stronger model. Two cheap models that agree are usually
  right, so the strong model is paid for only on the hard cases.
\item \emph{Confidence gate}: call one model that exposes token log-probabilities; compute a
  confidence score with coefficients carried in the plan; if it exceeds the plan's threshold return
  the answer, otherwise escalate. Shipping the coefficients in the plan lets the daemon run the
  gate without holding the performance table.
\item \emph{Majority vote}: call three or more models and return the answer of the highest-ranked
  member whose extracted answer matches at least one other member's; if no two agree, return the
  first member's answer.
\end{itemize}

\paragraph{Example exchange.} A request for a code task with visible tests, and the response
(model identifiers from an earlier, smaller pool; speed values rounded).
{\footnotesize
\begin{verbatim}
POST /cloud/v1/route
{
  "category": "CODE", "format": "code", "in_tokens": 412,
  "priority": {"quality": 8, "cost": 2, "speed": 0},
  "pool": "ollama-q4",
  "candidates": ["qwen2.5-coder:3b", "gemma3:4b", "qwen3:4b", "qwen3:8b"],
  "loaded": ["qwen3:4b"],
  "speed": {"qwen3:4b": {"sec_per_in_token": 0.002, "sec_per_out_token": 0.03,
                         "reload_s": 0.0, "ttft_ms": 1000, "ttft_in_tokens": 200},
            "qwen3:8b": {"sec_per_in_token": 0.004, "sec_per_out_token": 0.05,
                         "reload_s": 3.0}},
  "tests_available": true, "conf_supported": true, "streaming": false,
  "daemon": {"version": "1.0.0", "os": "darwin-arm64"}
}

200 OK
{
  "plan": {"kind": "cascade_sequential",
           "steps": ["qwen2.5-coder:3b", "gemma3:4b", "qwen3:8b"],
           "escalation": null, "stop_rule": "tests_pass", "theta": null},
  "single": "qwen3:8b",
  "alternatives": ["qwen3:4b", "gemma3:4b"],
  "estimates": {"chosen":   {"id": null,      "cost": 0.42, "time_s": 4.1, "acc": 0.91},
                "baseline": {"id": "qwen3:8b", "cost": 1.00, "time_s": 9.2, "acc": 0.89}},
  "rationale": "CODE/code with visible tests: sequential cascade beats qwen3:8b alone
                on expected accuracy at 0.42x compute.",
  "pool_version": "2026-09-16", "monitor_update_no": 12,
  "lease_until": "2026-09-23T00:00:00Z", "plan_token": "<signed token>"
}
\end{verbatim}
}

\section{Measurement and implementation details}
\label{app:measurement}
\label{app:impl}

\paragraph{Classifier.} The category is produced by
\field{paraphrase-multilingual-MiniLM-L12-v2} exported to ONNX and run with ONNX Runtime, followed
by a linear head trained on 25{,}156 cleaned prompts drawn from the benchmark families of
Section~\ref{sec:measurement}, plus surface features that detect code. Only the latest user
message is classified. The format detector is rule-based and covers English and ten other
languages.

\paragraph{Decoding and scoring.} The calling conditions are in Section~\ref{sec:measurement}.
Multiple-choice and classification answers are extracted by a fixed set of patterns and compared
exactly, and numeric answers are normalised before comparison. In the commercial round, of 7{,}840 multiple-choice answers, zero were unmarked free text
and seven (0.09\%) failed extraction, all of them empty responses from a refusal or content
filter.

\paragraph{Performance table.} For each pool the cloud service stores: (i) for each (category, format)
cell and each model, the measured accuracy and the number of samples; (ii) the same per category,
used when a cell is empty; (iii) per-model prices per input and output token, in currency for
commercial models and in a compute proxy for local ones; (iv) per-model speed parameters, fixed
latency, seconds per input token, seconds per output token, and time to first token; (v) expected
output length per task kind; (vi) the definitions and measured accuracies of composite plans; and
(vii) per-model attributes such as context window and whether log-probabilities are available.

\end{document}